\documentclass[runningheads]{llncs}

\usepackage[T1]{fontenc}

\usepackage{newtxtext}       
\usepackage[varvw]{newtxmath}  

\usepackage{amsmath,amsfonts}
\usepackage{algorithmic}
\usepackage{algorithm}
\usepackage{array}
\usepackage[caption=false,font=normalsize,labelfont=sf,textfont=sf]{subfig}
\usepackage{textcomp}
\usepackage{stfloats}
\usepackage{url}
\usepackage{verbatim}
\usepackage{graphicx}
\usepackage{tabularx}
\usepackage{cite,booktabs}

\usepackage[toc,page]{appendix}
\usepackage{adjustbox}
\usepackage{pdflscape}
\usepackage{float} 
\usepackage[table]{xcolor}
\usepackage{hyperref}
\usepackage{tikz}
\usetikzlibrary{
  arrows.meta,
  positioning,
  shapes.geometric,
  shapes.symbols,
  shapes.misc,
  fit,
  calc,
  backgrounds
}

\usepackage{pdfpages}
\usepackage{xr-hyper}

\newcommand{\methodName}[0]{LLM-OpBench}

\begin{document}

\title{LLM-OpBench: Efficient Benchmarking and Selection of LLM Operators for Automated Algorithm Design}
\titlerunning{LLM-OpBench}


\author{Iryna Kovalchyk\textsuperscript{1}, Koen Simonides\textsuperscript{1}, Thiago Rios\textsuperscript{2}, Thomas H.W. B{\"a}ck\textsuperscript{1}, Anna V. Kononova\textsuperscript{1}, Niki van Stein\textsuperscript{1}
}
%
\institute{Leiden University, Rapenburg 70, 2311 EZ Leiden, Netherlands \and
Honda Research Institute Europe GmbH, Carl-Legien-Straße 30, 63073 Offenbach am Main,Germany
}

\maketitle           

\begin{abstract}
Large language model-driven evolutionary frameworks such as LLaMEA discover optimization algorithms by using prompts as variation operators. Despite their central role in the search process, these variation operators are chosen ad hoc (typically uniformly at random), and their cost and effectiveness across the search are largely unknown. In this paper, we propose \methodName\, a benchmarking methodology for evaluating prompt operators through isolated parent-child comparisons, allowing their individual effects to be assessed independently of population dynamics and selection processes in full evolutionary runs, which requires less cost than full runs.
We experimentally evaluate ten mutation and crossover operators on the MA-BBOB benchmark suite with two LLM backbones (Gemini-3-flash and Qwen3-Coder). We also propose and evaluate offline and adaptive online operator selection strategies using complete evolutionary runs to determine whether informed operator selection improves optimization performance compared to uniform random selection. The results show that prompt operators differ in reliability in generating valid offspring, step size, and effect on code structure, and their utility depends on parent fitness. There is no single operator that performs best throughout the whole search. 
Furthermore, crossover operators perform competitively with mutation in isolation and contribute the most to improvements in later generations. Finally, informed operator selection strategies like SW-UCB-L consistently outperform uniform random sampling for both LLM backbones. All three informed operator selection strategies outperform random selection from generation 10 onward for Gemini-3-flash, while for Qwen3-Coder, this advantage appears after the first generation. Our results show that operator choice should be treated as an explicit, learnable component of automated algorithm design.
\end{abstract}

\keywords {Prompt strategies, LLMs, automated algorithm design}

\section{Introduction}
Metaheuristic algorithms are required to solve complex optimization problems in industry. 
However, designing a metaheuristic for a given optimization problem is difficult due to the large number of available operators and the even greater number of ways to combine them~\cite{santamaria2024}. Large language models (LLMs) offer a different route to automated algorithm design (AAD): instead of configuring predefined components, as in modular frameworks such as modCMA~\cite{modCMA}, modDE~\cite{modDE}, and PSO-X~\cite{PSOX}, they generate and modify executable algorithm code directly. Frameworks such as AEL~\cite{liu2023algorithmevolutionusinglarge}, EoH~\cite{pmlr-v235-liu24bs} and LLaMEA~\cite{vanstein2025llamealargelanguagemodel} embed an LLM in an evolutionary loop for AAD~\cite{vanstein2026benchmarking}. In this loop, a prompt together with one or more parent algorithms becomes a new candidate algorithm. The prompt thus acts as a \emph{variation operator}, and the quality of the discovered algorithms depends directly on which prompts are used.

Despite this central role, prompt operators are typically designed by hand, applied uniformly at random, and rarely analyzed in isolation. In classical evolutionary computation, the behavior of mutation and recombination has been studied for decades. For LLM-based operators, there are only a few studies that assess how large LLM mutations are~\cite{2025controlling,van_stein_2026_24276212} and how to control that with different prompts, but there is no research on which prompt operator to use when or whether their usefulness depends on the quality of the parent or the stage of the search. LLaMEA, for instance, relies exclusively on mutation prompts, although recombination is a core operator in evolutionary search. Because every offspring costs an LLM call and a full algorithm evaluation, an uninformed operator choice wastes a substantial part of the search budget.

In this paper, we address this gap with \methodName, a methodology that characterizes prompt operators through isolated parent-child comparisons independent of the complete AAD loop. The results of this benchmarking tool are directly applicable in any LLM-based AAD framework. We sample previously evaluated algorithms from historical AAD runs, apply a single operator to produce an offspring, and measure the resulting fitness change relative to the best parent. This removes the confounding effects of population dynamics and selection when we would evaluate complete AAD runs, and provides operator profiles conditioned on parent quality. We use \methodName\ to analyze a set of $10$ mutation and crossover operators on MA-BBOB~\cite{vermetten2023mabbobproblemgeneratorblackbox}, which builds on the 24 BBOB functions~\cite{hansen2009bbob}, with two LLM backbones. All runs use the BLADE toolbox~\cite{vanstein2025blade} for logging and reproducibility. We then test whether the resulting operator knowledge improves complete AAD runs in LLaMEA by comparing offline selection strategies derived from the operator profiles and an online bandit strategy against uniform random selection.

\begin{figure*}[!ht]
    \centering
    \resizebox{\textwidth}{!}{%
        \input{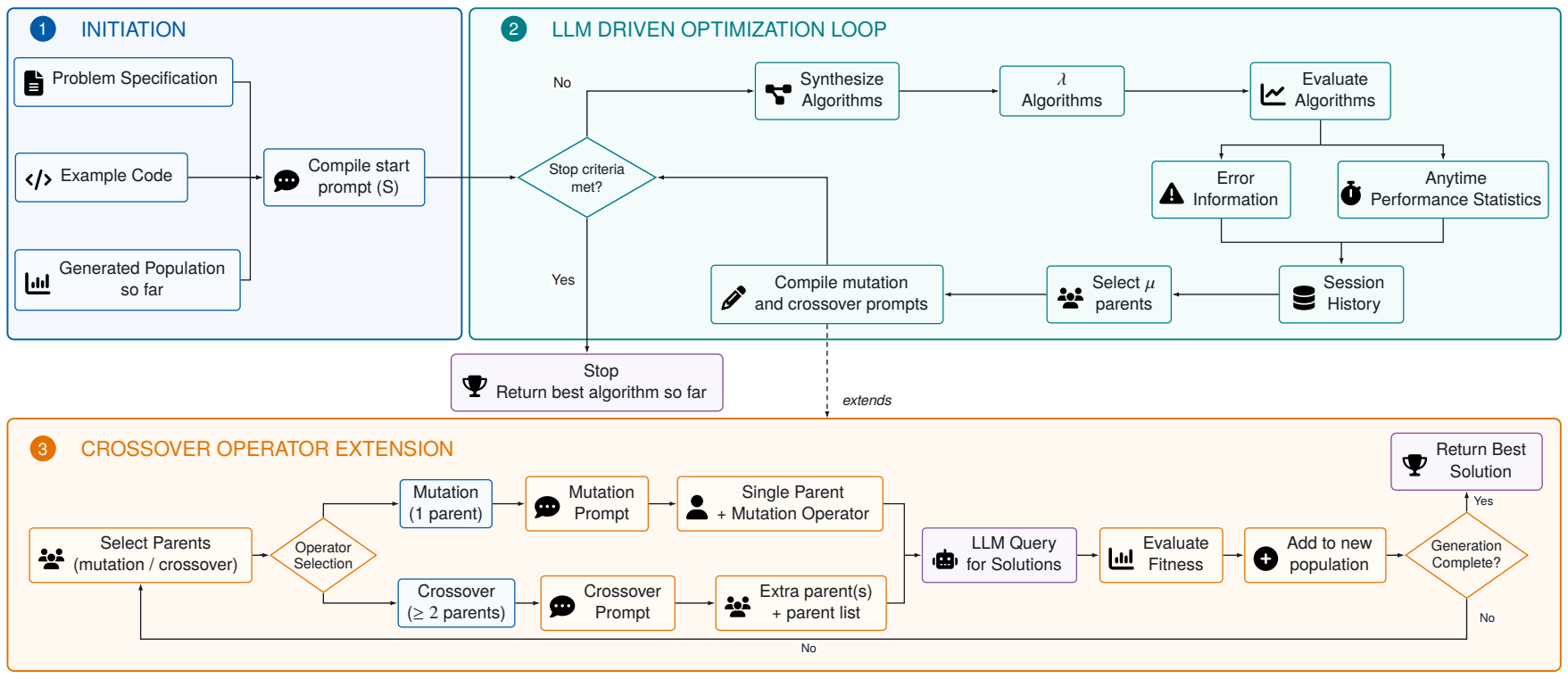}
    }
    \caption{Overview of the LLaMEA framework (blocks 1 and 2) and crossover operator extension (block 3). The proposed method provides 2 types of operators, namely mutation and crossover. 
    }
    \label{fig:llamea_workflow}
\end{figure*}

The main contributions of this work are:
\begin{enumerate}
    \item \textbf{A methodology for isolated operator evaluation.} We introduce \methodName, which allows characterization of prompt operators through isolated parent-child comparisons conditioned on parent fitness.
    \item \textbf{Introduction of LLM-based crossover operators.} We extend LLaMEA (see Fig.\ref{fig:llamea_workflow}) with LLM-based crossover operators and characterize ten mutation and crossover operators in terms of fitness improvement, exploration-exploitation behavior, reliability (recovery and invalidation) and structural code changes. Operators differ clearly on all of these axes, and no single operator is best across all parent-fitness regions.
    \item \textbf{Informed operator selection.} We derive offline selection strategies (Top-k and Geometric) from the operator profiles and propose an online strategy based on sliding-window UCB~\cite{SWUCB}. We compare all three strategies against uniform random selection in complete LLaMEA runs with two LLM backbones, and show when operator knowledge helps and when it does not.
\end{enumerate}

\section{Related work} \label{related_work}

Embedding LLMs shifted AAD from searching over predefined algorithmic components to directly generating and modifying executable code.
Below, we summarize related work per method class.
\subsubsection*{LLM-Based AAD and search operators}
Existing LLM-based AAD frameworks employ different mechanisms for generating, modifying, and selecting candidate algorithms. FunSearch\cite{romera2024mathematical} generates specific code components within a predefined structure for mathematical function discovery. 
In a similar work, Algorithm Evolution using LLM (AEL)\cite{liu2023algorithmevolutionusinglarge} extends LLM-based search to guide search over heuristics and explicitly introduces initialization, mutation, and crossover prompts. 
Evolution of Heuristics (EoH)\cite{pmlr-v235-liu24bs} adapts the AEL idea using a predefined pool of evolutionary operators with different intended exploration and exploitation functions.
LLaMEA~\cite{vanstein2025llamealargelanguagemodel} was the first method to search over complete metaheuristic algorithms for black-box optimization problems using LLMs to iteratively generate, evaluate, mutate, and select candidate algorithms. Fitness is measured by the mean normalized Area Over the Convergence Curve (AOCC), which captures optimization performance throughout the evaluation budget rather than solely the final objective value, and guides evolutionary selection.
More recent work extends LLaMEA's evolutionary loop with additional components, such as in-the-loop hyperparameter optimization (LLaMEA-HPO~\cite{van2024loop}) and quality diversity selection strategies (ShinkaEvolve~\cite{lange2026shinkaevolve}). 
Frameworks such as ReEvo~\cite{NEURIPS2024_4ced59d4} and AlphaEvolve~\cite{novikov2025alphaevolvecodingagentscientific} try to reduce dependence on manually designed operators. More specifically, ReEvo uses a reflection approach to give the LLMs feedback for subsequent heuristic generations, and AlphaEvolve co-evolves the variation prompts. 
However, none of these works rigorously investigated the effects of different mutation and crossover operators used during evolutionary runs and their effectiveness across different search phases.
\subsubsection*{Structural and fitness-landscape analysis}
Code Evolution Graphs (CEGs)~\cite{10.1145/3712256.3726328} and fitness-landscape analysis of LLM-assisted Algorithm Search (LAS)~\cite{10.1145/3787585} provide complementary graph-based approaches to analyzing evolutionary search in AAD. Both represent candidate algorithms as nodes and evolutionary transitions as edges. CEGs emphasize code properties, such as token count and cyclomatic complexity, derived from abstract syntax trees, while LAS examines search-space topology and fitness landscapes, revealing multimodality, sparse connectivity, and dependence on the optimization problem and LLM. Together, they help characterize how variation operators influence code structure, complexity, similarity, fitness, and evolutionary trajectories.
Although these visualization tools already shed light on how different operators affect search behavior, we still have limited understanding of how to use this information to decide which operator to apply during evolution.

In summary, the existing work leaves a research gap. Existing AAD frameworks can generate effective algorithms. Structural analyses establish that these operations modify code in systematically different ways. Fitness-landscape analysis demonstrates that operators induce different exploration patterns in a heterogeneous, problem-dependent search space. 
No specific technique shows how to translate this information into an operator-selection policy during LLM-driven evolution. 

\section{\methodName: Characterizing LLM-operators} \label{method}
Evaluating operator effectiveness within complete evolutionary runs is challenging due to confounding effects, such as population dynamics, which influence the quality and diversity of available parents, and selection mechanisms, which determine which solutions survive and contribute to subsequent generations. These factors make it difficult to isolate individual operator contributions. To address this, we propose an isolated operator-evaluation methodology, \methodName\ to characterize LLM-based variation operators independently of complete evolutionary runs.

\subsubsection*{Methodology}
We define an LLM evolutionary operator $i$ as a triple $i =(s, |P|, \mathtt{LLM})$ where $s$ is a text string (prompt) specifying how the parent solutions should be modified (see Table \ref{tab:colored_blocked_operators}), $|P|$ is the number of parent solutions and it specifies the number of parent solutions provided as input, and $\mathtt{LLM}$ is the model on which the prompt is being used (see Appendix Table \ref{tab:mut_cross_table}). This formulation is independent of a specific evolutionary AAD framework, which allows such operators to be integrated into different LLM-based evolutionary approaches.
Our methodology samples previously evaluated algorithms from completed evolutionary AAD runs as parent solutions and applies a single operator while preserving the original problem specification and evolutionary context. We evaluate this approach using historical LLaMEA runs (see historical data at mabbob\_data\_\{model\_name\} on \href{https://doi.org/10.5281/zenodo.23371456}{Zenodo}). The newly generated offspring is evaluated independently, and operator effectiveness is measured by the change in fitness relative to the strongest parent:
\[
\Delta f =
\max(f_{\mathrm{child}},0)
-
\max\!\left(
\max_{p\in P}f_p,
0
\right),
\]
where $P$ denotes the set of parent solutions.
Positive values indicate improvement over the best parent, while negative values indicate deterioration. We repeat this sampling and evaluation process $n$ times for each operator $i$ to build a performance profile.

\subsubsection*{Bin distribution}
To assess how operator effectiveness depends on parent-solution quality, we analyze operator performance conditional on parent fitness. We divide the observed parent-fitness distribution into $n=12$ bins containing approximately equal numbers of samples, with all zero fitness samples grouped into a single bin. Here, zero fitness refers to a normalized value of $0$, including algorithms that failed evaluation (originally assigned $-\infty$) and algorithms with an actual fitness of $0$. Missing or non-finite fitness values are also mapped to $0$ during preprocessing.
We therefore determine the bin boundaries from the empirical parent-fitness distribution rather than by dividing the fitness range into equal-width intervals. This reduces the imbalance in the number of observations available for different fitness regions and provides more comparable statistical support for estimating operator performance across the evolutionary search.

\section{Operator Selection Strategies} \label{op_selection_str}
As discussed in Section \ref{method}, we can use this information for selecting a suitable operator.
We propose the following strategies for offline selection:
\subsubsection{Top-k selection}
For each fitness bin $b$ and operator $i$, we compute the average positive fitness improvement, where $N_{b,i}$ denotes the number of sampled applications of operator $i$ within bin $b$.
Formally, let $T_b$ denote the set containing the $k$ highest-ranked operators for bin $b$. In our case, $k = 3$; therefore, we refer to this method as Top-3 in Section \ref{setUp} and \ref{results}.
The probability of selecting operator $i$ is defined as $ P(i \mid b)$. 
\[
q(b, i)
=
\frac{1}{N_{b,i}}
\sum_{k=1}^{N_{b,i}}
\max(\Delta f_k, 0),
\qquad
P(i \mid b)
=
\begin{cases}
\frac{1}{k}, & i \in T_b \\
0, & \text{otherwise}
\end{cases}.
\]
This offline strategy exploits historical operator-performance information while retaining stochasticity among the three highest-ranked operators.
When a parent-fitness bin contains no samples, for example in high-fitness regions not covered by the preprocessing data, all operator effectiveness estimates (average positive fitness gains) are initialized to zero. This results in tied rankings, resolved by the predefined operator order, with Top-k assigning equal selection probabilities of $1/k$ to the first $k$ operators and $0$ to the remaining operators. 

\subsubsection{Geometric selection}
Geometric selection, an offline method, follows the fitness-conditioned operator ranking of Top-k but assigns non-zero probabilities to all operators using decreasing weights geometrically. The resulting operator probabilities are obtained by normalization:
\[
w_i = \lambda^{- (r_b(i)-1)}, \qquad
P(i \mid b)
=
\frac{w_i}{
\sum_j w_j
}.
\]
where $r_b(i)$ is the rank of operator (i) in fitness bin (b), and $\lambda > 1$ controls selection pressure. Larger values favor exploitation (e.g., $\lambda=2$ doubles the selection probability between consecutive ranks), while values closer to one promote exploration through flatter distributions. We use $\lambda=1.3$ to favor higher-ranked operators while maintaining greater exploration among lower-ranked ones.

\subsubsection{Sliding Window UCB}
We also propose and benchmark an online operator selection strategy using a Sliding-Window Upper Confidence Bound(SW-UCB) strategy, which does not rely on the offline learned distribution. 
SW-UCB models operator selection as a non-stationary multi-armed bandit, treating each operator as an arm. The observed offspring fitness improvement serves as the reward, bounded to $[0,1]$, with non-improving operators receiving zero reward. At iteration \(t\), the operator with the highest UCB score is selected:
\[
i^* = \arg\max_i \left[
\frac{s_i}{n_i} +
c\sqrt{\frac{\log(\min(t,\tau))}{n_i}}
\right],
\]
where $t$ denotes the current iteration, \(s_i\) is the sum of observed rewards for operator \(i\), \(n_i\) is the number of times it has been selected within the sliding window \(\tau\), and \(c\) is the exploration coefficient controlling the exploration–exploitation balance, with higher values favoring less frequently selected operators.
In Section \ref{results}, we refer to SW-UCB-L as the SW-UCB method with a large sliding window. This method has $\tau=120$, $c=0.9$, favoring longer-term performance estimates. 

\subsection{Evaluation} \label{evaluation}
Uniform random operator sampling (the default in LLaMEA and most other LLM-EC methods), here referred to as the Random method, serves as the uninformed baseline. We evaluate the resulting strategies in complete LLaMEA runs to determine whether offline operator-performance knowledge or online adaptive selection improves evolutionary search compared to Random (see Appendix Fig.\ref{appendix:random_baseline}).
To assess the operators' exploration–exploitation characteristics, we use the following metrics (see Appendix Table \ref{tab:operator-meta-effects}):

\subsubsection{Recovery and Invalidation Rate}
Operator reliability is quantified using the recovery rate $R$ and the invalidation rate $I$:
\[
R_i =
\frac{
N^i_{\mathrm{recovered}}
}{
N_{\mathrm{invalid\;parents}}
},
\qquad
I_i =
\frac{
N^i_{\mathrm{invalidated}}
}{
N_{\mathrm{valid\;parents}}
}.
\]
Here, $N^i_{\mathrm{recovered}}$ and $N^i_{\mathrm{invalidated}}$ count valid offspring from invalid parents and invalid offspring from valid parents, respectively, under operator $i$. The denominators $N_{\mathrm{invalid\;parents}}$ and $N_{\mathrm{valid\;parents}}$ represent the corresponding parent totals. For crossover, parent sets are classified as invalid or valid only when all parents share that status. Mixed-validity sets are excluded from reliability metrics but retained for fitness and structural analyses.

\subsubsection{Normalized Line Divergence}
The magnitude of code modifications is measured using the normalized divergences of code lines:
\[
D
=
\frac{1}{|P|}
\sum_{p\in P}
\frac{
L_{\mathrm{diff}}(p,\mathrm{child})
}{
\max\!\left(
L_p,
L_{\mathrm{child}}
\right)
},
\]
where $P$ denotes the set of parent solutions, $L_{\mathrm{diff}}(p,\mathrm{child})$ is the number of inserted and deleted lines reported by a line-based diff algorithm between parent $p$ and the offspring, and $L_p$ and $L_{\mathrm{child}}$ denote the corresponding program lengths.
Since modified lines are counted as both a deletion and an insertion, the normalized line divergence is bounded by $0 \leq D \leq 2$ (see Appendix Fig.~\ref{struc_eff}).

\subsubsection{Relative Token and Cyclomatic Complexity Change}
Changes in program size and cyclomatic complexity are measured relative to the average parent:
\[
\Delta_{\mathrm{tokens}}
=
\frac{
T_{\mathrm{child}}-\bar{T}_{\mathrm{parent}}
}{
\bar{T}_{\mathrm{parent}}
},
\qquad
\Delta_{\mathrm{cc}}
=
\frac{
C_{\mathrm{child}}-\bar{C}_{\mathrm{parent}}
}{
\bar{C}_{\mathrm{parent}}
},
\]
where $\bar{T}_{\mathrm{parent}}$ and $\bar{C}_{\mathrm{parent}}$ denote the average token count and cyclomatic complexity of the parent solutions, respectively.
Token counts and cyclomatic complexity are computed using the \textit{Lizard} static analysis tool~\cite{lizard}.

\section{Experiment setup} \label{setUp}

In this experiment, we run the complete evolutionary loop of LLaMEA over the MA-BBOB problem set~\cite{vermetten2023mabbobproblemgeneratorblackbox}. We evaluate different operator-selection strategies using BLADE~\cite{vanstein2025blade}, which was designed specifically to benchmark LLM-EC algorithms.

We utilized different LLMs in our experiments, since operator behavior potentially depends on the selected LLM. Therefore, we used the following set to represent the cloud-hosted model and open-weight coding models, which also vary in size. We use Gemini-3-flash-preview~\cite{gemini3flashpreview2025} (Gemini3) via the Gemini API and Qwen3-Coder-30B-A3B-Instruct~\cite{qwen3technicalreport} (Qwen3) via Hugging Face Inference API. Each model was run with $top\_p = 1$ to preserve diversity, meaning no token is excluded through nucleus sampling, and temperature $= 0.8$ to favor higher-probability tokens while keeping the sampling diverse. 
We conducted a two-stage experimental design: First, we performed the isolated operator characterization using \methodName. Second, we ran a complete LLaMEA with different operator selection strategies to assess whether the learned operator characterization transfers to new AAD runs.

\subsubsection{\methodName}
We first conducted full LLaMEA runs using the BLADE framework~\cite{vanstein2025blade} to obtain a dataset of candidate algorithms at different stages of evolution. These runs were performed on the $5$-dimensional MA-BBOB benchmark, which constructs optimization landscapes from affine combinations of the $24$ noiseless BBOB functions, using $20$ predefined training instances. The dataset originates from $5$ LLaMEA configurations, each executed with $5$ independent random seeds and an evaluation budget of $100$ candidate algorithms, yielding a maximum of $2500$ generated solutions (see Appendix Fig.\ref{appendix:method_setup}).
\begin{algorithm}[!ht]

\caption{Operator Evaluation using \methodName.}
\label{alg:operator_prompt_evaluation}

\begin{algorithmic}

\STATE \textsc{\methodName}$(D,T,O,M,B)$

\STATE \textbf{input:} LLaMEA dataset $D$, task prompt $T$,
operator set $O$, LLM $M$, evaluation budget $B$

\STATE \textbf{initialize} $\mathcal{E} \gets \emptyset$

\FOR{each operator $o \in O$}

    \STATE retrieve operator prompt $P_o$ and parent count $k_o$

    \IF{$k_o = 1$}
        \STATE construct single-parent prompt using $T$ and $P_o$
    \ELSE
        \STATE construct crossover prompt using $T$, $P_o$, and $k_o$
    \ENDIF

    \WHILE{budget $B$ is not exhausted}

        \STATE select $k_o$ parent solution(s) from $D$

        \STATE construct prompt and generate offspring using $M$

        \IF{offspring is valid}

            \STATE evaluate offspring on MA-BBOB

            \STATE obtain $f_{\mathrm{child}}$ and $f_{\mathrm{parent}}$

            \STATE $\Delta f \gets
            f_{\mathrm{child}} - f_{\mathrm{parent}}$

            \STATE record $\Delta f$ and $f_{\mathrm{child}}$

        \ELSE

            \STATE record invalid offspring

        \ENDIF

    \ENDWHILE

    \STATE calculate operator effectiveness $E_o$

    \STATE $\mathcal{E} \gets
    \mathcal{E} \cup \{(o,E_o)\}$

\ENDFOR

\STATE \textbf{return} $\mathcal{E}$

\end{algorithmic}

\end{algorithm}

Using this data set, we independently evaluate evolutionary operators through isolated parent-child comparisons, known as \textbf{\methodName} (Algorithm~\ref{alg:operator_prompt_evaluation}). For each sampled parent or parent set, a single mutation or crossover operator is applied while preserving the original optimization problem and evolutionary context. The generated offspring is then evaluated on the same MA-BBOB problem configuration as its parents. Operator effectiveness is quantified by the difference in fitness between the offspring and its best parent. This approach provides empirical estimates of operator effectiveness as a function of parent quality, independently of the population dynamics of full evolutionary runs.
Based on the \methodName~ results, we generate distributions for the offline strategies that we then assess inside LLaMEA on full AAD runs. 
All evaluations are performed using the same problem configuration: $20$ distinct MA-BBOB training instances, $5$-dimensional problems, $5$ independent seeds, $100$ MA-BBOB test instances, and a maximum of $100$ candidate algorithms per independent LLaMEA run. We evaluate five different operator selection strategies with an evaluation budget of $2000 \times d$, where $d$ is the problem dimensionality. For each independent experimental run, LLaMEA is set to a $(4+4)$ configuration (four parents and four offspring per generation using elitism selection).
All the generated algorithms, their evaluation, and the evolutionary traces are available on \href{https://doi.org/10.5281/zenodo.23371456}{Zenodo}.
To analyze the impact of the different additional operators introduced, we use as a baseline vanilla LLaMEA with a \textit{default} mutation operator and a uniform random operator selection strategy, which we refer to as \textit{Random}. Specifically, \textit{Random} has no operator knowledge, \textit{Top-3} and \textit{Geometric} have offline operator-performance knowledge, and \textit{SW-UCB} learns operator-performance knowledge online.

\section{Results} \label{results}

\begin{table}[!ht] 
\centering                                                                          \small   
\caption{Mean and standard deviation of the final best fitness and normalized area under the best-so-far fitness curve (AUC) obtained by each operator selection strategy on test instances. }   
\begin{tabular}{l|cccc|cccc}
\toprule
& \multicolumn{4}{c|}{\textbf{Gemini3}} & \multicolumn{4}{c}{\textbf{Qwen3}} \\
\multicolumn{1}{l|}{\textbf{Methods}}  & \textbf{Mean $\uparrow$} & \textbf{Std}  & \textbf{Mean\_AUC $\uparrow$} & \textbf{Std\_AUC} &\textbf{Mean $\uparrow$} & \textbf{Std} & \textbf{Mean\_AUC $\uparrow$} & \textbf{Std\_AUC}\\ 
\midrule
Random  & 0.7994 & 0.0487  & 0.7608 & \textbf{0.0334} &  0.6615 & 0.1403 & 0.6010 & 0.1220 \\
SW-UCB-L  & \textbf{0.8194} & \textbf{0.0249}& \textbf{0.7830} & 0.0553 & 0.7769 & 0.0382 & 0.7021 & 0.0772\\
Top3  & \textbf{0.8194} & 0.0305 & 0.7771 & 0.0813  & 0.6824 & 0.1786 & 0.6182 & 0.1483\\  
Geometric-S & 0.8186 & 0.0340 & 0.7608 & 0.0548 & \textbf{0.7888} & \textbf{0.0135} & \textbf{0.7392} & \textbf{0.0284}\\    
\bottomrule
\end{tabular}

\label{tab:selection-performance}      
\end{table}

In Table \ref{tab:selection-performance}, we summarize the performance of offline and online operator selection strategies by reporting the mean and standard deviation of the final best fitness and the area under the curve (AUC) across $5$ independent runs for both LLM backends. For Gemini3, SW-UCB-L and Top-3 achieve the highest mean final fitness (0.8194), while SW-UCB-L obtains the highest mean AUC (0.7830). SW-UCB-L also exhibits the lowest standard deviations for both final fitness (0.0249) and AUC (0.0153), indicating more consistent performance across runs. For Qwen3, Geometric-S achieves the highest mean final fitness (0.7888) and AUC (0.7392), together with the lowest standard deviations (0.0135 and 0.0284, respectively). Also, see the average fitness improvement obtained by each operator in Appendix Table \ref{tab:operator-bin-performance}.
\begin{table*}[!ht]                   
\centering                                                                          
\caption{Average acceptance rate, acceptance, and average fitness gain statistics across all selection strategies for each operator and two LLMs.}            
\begin{adjustbox}{width=\linewidth} 
\begin{tabular}{l|ccc|ccc}                        
\toprule
& \multicolumn{3}{c|}{\textbf{Gemini3}}
& \multicolumn{3}{c}{\textbf{Qwen3}} \\

\textbf{Operator} &
\textbf{Accept Rate $\uparrow$} &
\shortstack[t]{\textbf{Accept Rate}\\\textbf{($>0.80$)}} &
\textbf{Avg. Accept $\Delta f$} &
\textbf{Accept Rate $\uparrow$} &
\shortstack[t]{\textbf{Accept Rate}\\\textbf{($>0.80$)}} &
\textbf{Avg. Accept $\Delta f$} \\          
\midrule
\verb|basic|	&	0.0214	&	0.0050	&	\textbf{0.0719}	&	0.0315	&	\textbf{0.0411}	&	0.0432	\\
\verb|new|	&	0.0406	&	0.0057	&	0.0164	&	0.0117	&	0.0000	&	0.0614	\\
\verb|simplify|	&	0.0335	&	0.0058	&	0.0094	&	\textbf{0.0449}	&	0.0072	&	0.0519	\\
\verb|refactor|	&	0.0286	&	0.0051	&	0.0483	&	0.0358	&	0.0000	&	0.0816	\\
\verb|restructure|	&	0.0278	&	0.0000	&	0.0199	&	0.0173	&	0.0000	&	0.0165	\\
\verb|correct|	&	0.0096	&	0.0000	&	0.0697	&	0.0413	&	0.0000	&	0.0518	\\
\verb|combine2|	&	0.0430	&	0.0176	&	0.0113	&	0.0362	&	0.0212	&	0.0129	\\
\verb|combine3|	&	\textbf{0.0520}	&	\textbf{0.0271}	&	0.0342	&	0.0340	&	0.0183	&	0.0276	\\
\verb|simplify2|	&	0.0445	&	0.0144	&	0.0090	&	0.0320	&	0.0000	&	0.0172	\\
\verb|new2|	&	0.0243	&	0.0141	&	0.0099	&	0.0234	&	0.0000	&	\textbf{0.0963}	\\
               \bottomrule
\end{tabular}                        
\label{tab:operator_perf_metrics}      
\end{adjustbox}
\end{table*}  
In Table \ref{tab:operator_perf_metrics}, accept rate denotes the fraction of operator applications that produced a new best-so-far solution. The average accept (improvement) size is computed only on successful improvements.
The acceptance rate above $0.80$ represents the proportion of operator applications that produce a new best-so-far solution when the current best-so-far fitness exceeds $0.80$.
The most effective above $0.80$ are \textit{combine3} (2.71\%) for Gemini3 and \textit{basic} (4.11\%) for Qwen3.




\definecolor{Basic}{HTML}{1F77B4}       
\definecolor{New}{HTML}{FF7F0E}         
\definecolor{Simplify}{HTML}{2CA02C}    
\definecolor{Refactor}{HTML}{D62728}    
\definecolor{Restructure}{HTML}{9467BD} 
\definecolor{Correct}{HTML}{8C564B}     
\definecolor{Combine2}{HTML}{E377C2}    
\definecolor{Combine3}{HTML}{7F7F7F}    
\definecolor{Simplify2}{HTML}{BCBD22}   
\definecolor{New2}{HTML}{17BECF}        

\begin{table}[!tb]
\caption{Definitions of the operators included in the experiments, with $|P|$ the parent count. Color-coded operator's full messages. Use as reference for figures \ref{selection_distribution_gemini3_vs_qwen3}, \ref{plot_explr_explt_all_points_gemini}, \ref{plot_explr_explt_all_points_qwen} since they follow the same palette. }
\label{tab:colored_blocked_operators} 
\centering
\begin{adjustbox}{width=\textwidth}
\renewcommand{\arraystretch}{1.25}
\setlength{\tabcolsep}{3pt}

\begin{tabular}{
ccc}
\toprule
\textbf{Identifier} & $|P|$ & \textbf{Message}\\
\midrule

\cellcolor{Basic}
\textcolor{black}{\texttt{Basic}}
& 1 & Refine the strategy of the selected algorithm to improve it.\\

\cellcolor{New}
\textcolor{black}{\texttt{New}}
& 1 & Generate a new algorithm that is different from the algorithms you have tried before.\\

\cellcolor{Simplify}
\textcolor{black}{\texttt{Simplify}}
& 1 & Refine and simplify the selected algorithm to improve it.\\

\cellcolor{Refactor}
\textcolor{black}{\texttt{Refactor}}
& 1 & Generate a new algorithm using core ideas from the selected algorithm.\\

\cellcolor{Restructure}
\textcolor{black}{\texttt{Restructure}}
& 1 & Modify the selected algorithm by introducing a meaningful structural change that alters its overall search behavior.\\

\cellcolor{Correct}
\textcolor{black}{\texttt{Correct}}
& 1 & Correct any mistakes in the selected algorithm.\\

\cellcolor{Combine2}
\textcolor{black}{\texttt{Combine2}}
& 2 & Combine the selected algorithms by inheriting key traits from both parents.\\

\cellcolor{Combine3}
\textcolor{black}{\texttt{Combine3}}
& 3 & Combine the selected algorithms by inheriting key traits from both parents.\\

\cellcolor{Simplify2}
\textcolor{black}{\texttt{Simplify2}}
& 2 & Simplify and recombine the selected algorithms, preserving only the most effective ideas from each.\\

\cellcolor{New2}
\textcolor{black}{\texttt{New2}}
& 2 & Generate a new algorithm that is different from the selected algorithms.\\

\bottomrule 
\end{tabular}
\end{adjustbox}  
\end{table}

\begin{figure}[!t]
\includegraphics[width=\columnwidth]{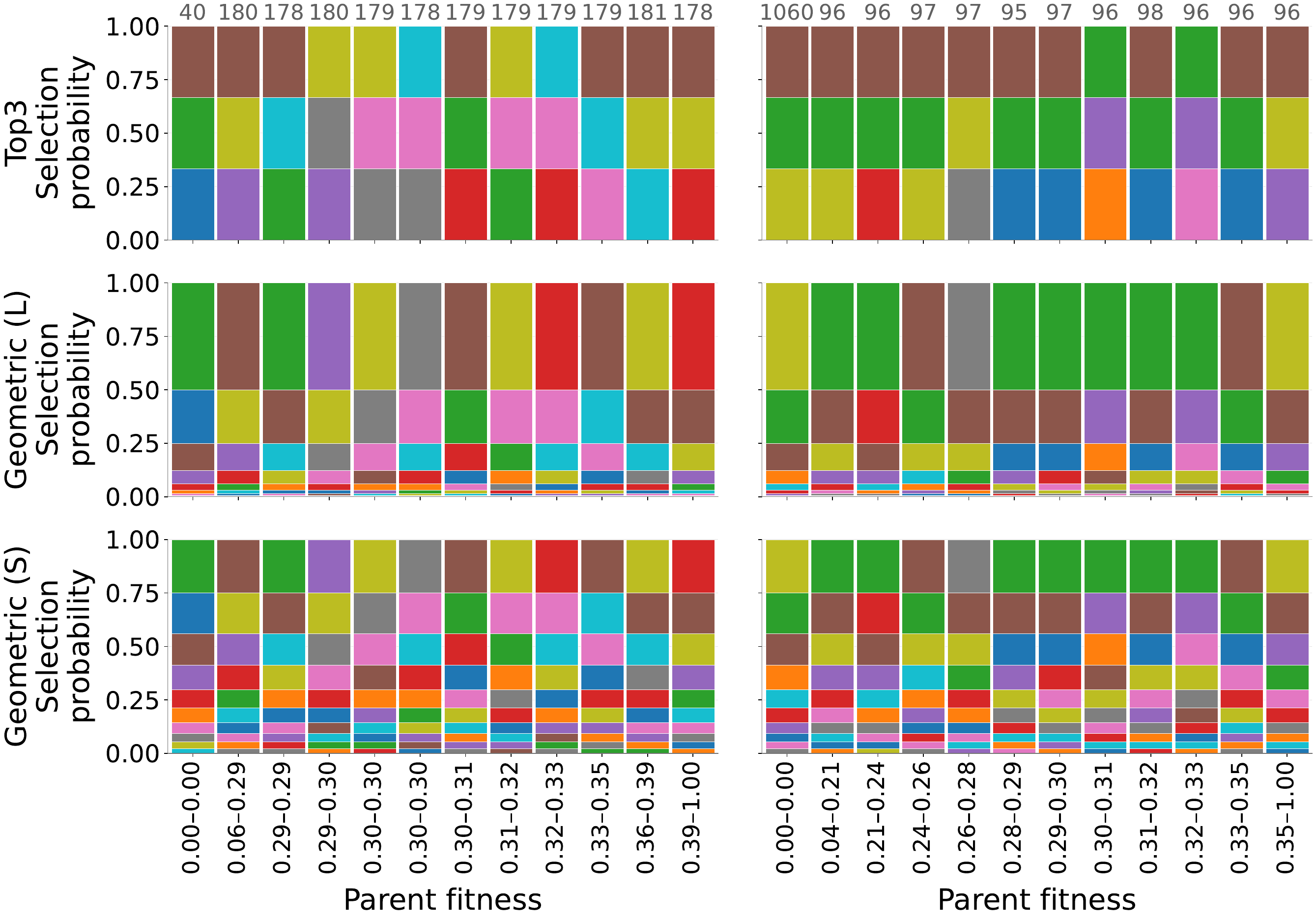}
\caption{Operator-selection probabilities across parent-fitness bins for different strategies. 
Bins contain approximately equal numbers of samples from all runs.
The figures highlight how operator preference changes with parent solution quality. The difference between these two plots is the backend LLM: \textit{Gemini3}, with $2010$ samples, on the left and \textit{Qwen3}, with $2120$ samples, on the right. }
\label{selection_distribution_gemini3_vs_qwen3}
\end{figure}

The prompt and color annotation for each operator mentioned in the results are defined in Table \ref{tab:colored_blocked_operators}.
Fig.\ref{selection_distribution_gemini3_vs_qwen3} both show the selection distribution of operators for the respective LLM backends. We grouped samples into similarly sized bins to show how different operators perform across fitness ranges for different methods. Fig.\ref {selection_distribution_gemini3_vs_qwen3} illustrates 2 Geometric selection methods, denoted as \textbf{S} and \textbf{L}; the difference is the $\lambda$ value: $\lambda=1.3$ and $\lambda=2$, respectively.  
This demonstrates that in different parent-fitness regions, for instance, the backend influence is evident, as different operators were preferred. However, the main pattern for both is to prefer \textit{correct}, \textit{simplify}, \textit{simplify2}  operators for both LLMs, and \textit{refactor} for Gemini3
which suggests that crossover and mutation operators are not interchangeable and perform differently on given regions. 

\begin{figure}[!t]
\includegraphics[width=\columnwidth]{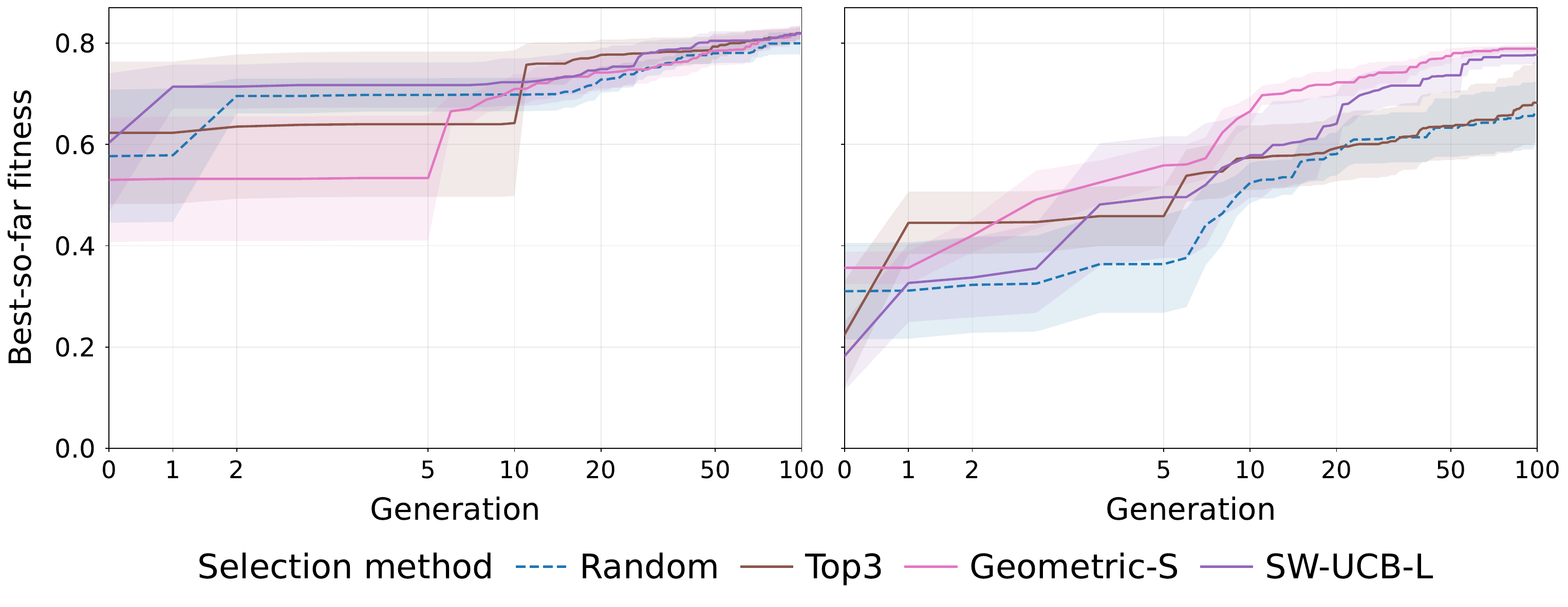}
\caption{Convergence in this case is mean best-so-far fitness over generations for Random, Top-3, Geometric-S, and SW-UCB-L for 2 backend LLMs. Colors denote operator-selection strategies. The Random baseline is shown as a dashed line, and all other strategies use solid lines. Shaded regions indicate ±1 standard error of the mean (SEM) across independent runs. 
The difference between these two plots is the backend LLM: \textit{Gemini3} on the left and \textit{Qwen3} on the right.}
\label{plot_convergence}
\end{figure}
In Fig.~\ref{plot_convergence}, the selection strategies exhibit different convergence behaviors across the two LLM backends. During the first 10-20 generations, Random remains competitive with most strategies. However, SW-UCB-L already shows superior performance for Gemini3, while for Qwen3, all online strategies, together with the offline Top-3 and Geometric-S strategies, outperform Random. Beyond the 20th generation, both online and offline strategies generally match or outperform the baseline, suggesting that informed operator selection becomes increasingly beneficial as evolution progresses.
After the 20th generation, both offline and online methods outperform or match the baseline. 

\begin{figure}[!t]
\includegraphics[width=\columnwidth]{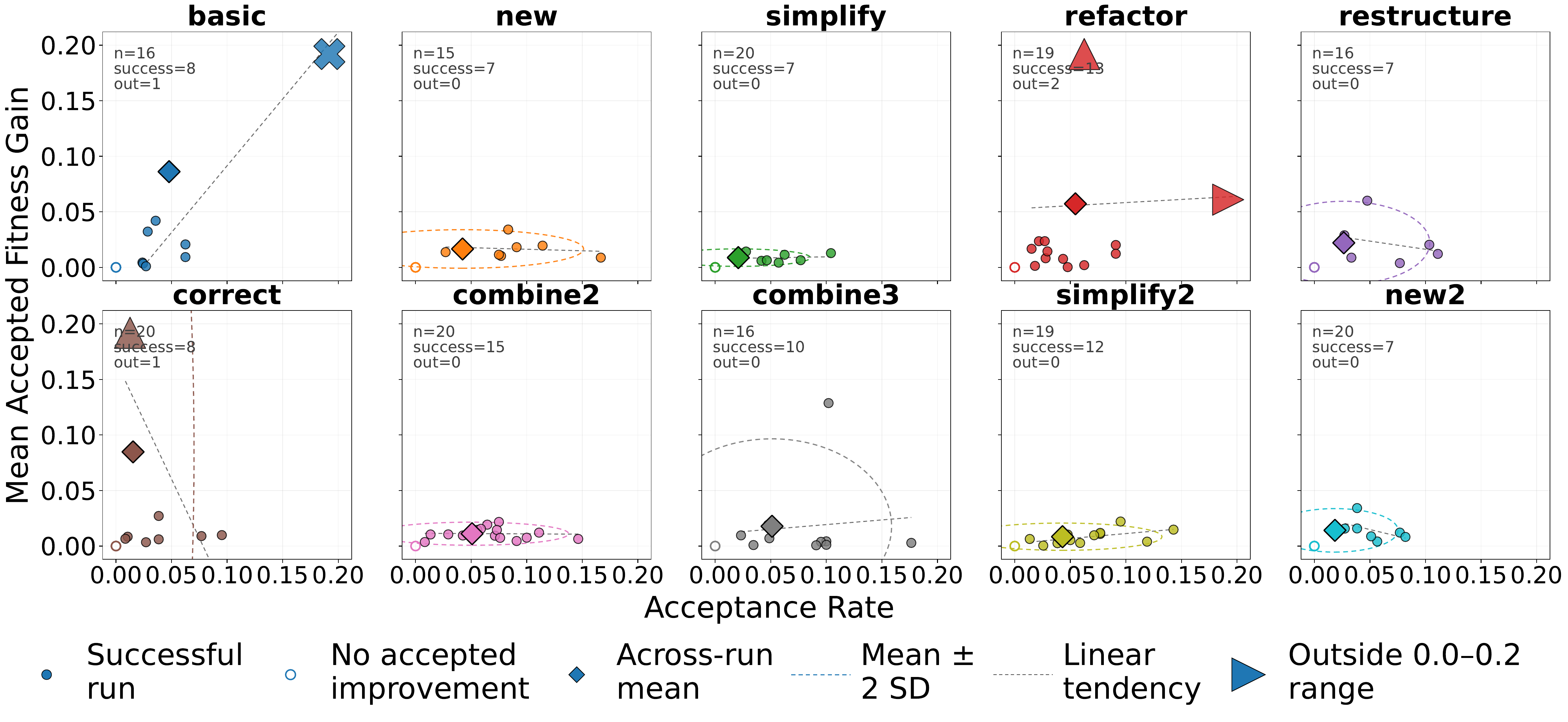}
\caption{Mean accepted fitness gain per operator, for all runs on \textit{Gemini3}. Each plot represents an operator (see Table \ref{tab:colored_blocked_operators} for color code). Ellipse radii are $2$ STDs.}
\label{plot_explr_explt_all_points_gemini}
\end{figure}

\begin{figure}[!t]
\includegraphics[width=\columnwidth]{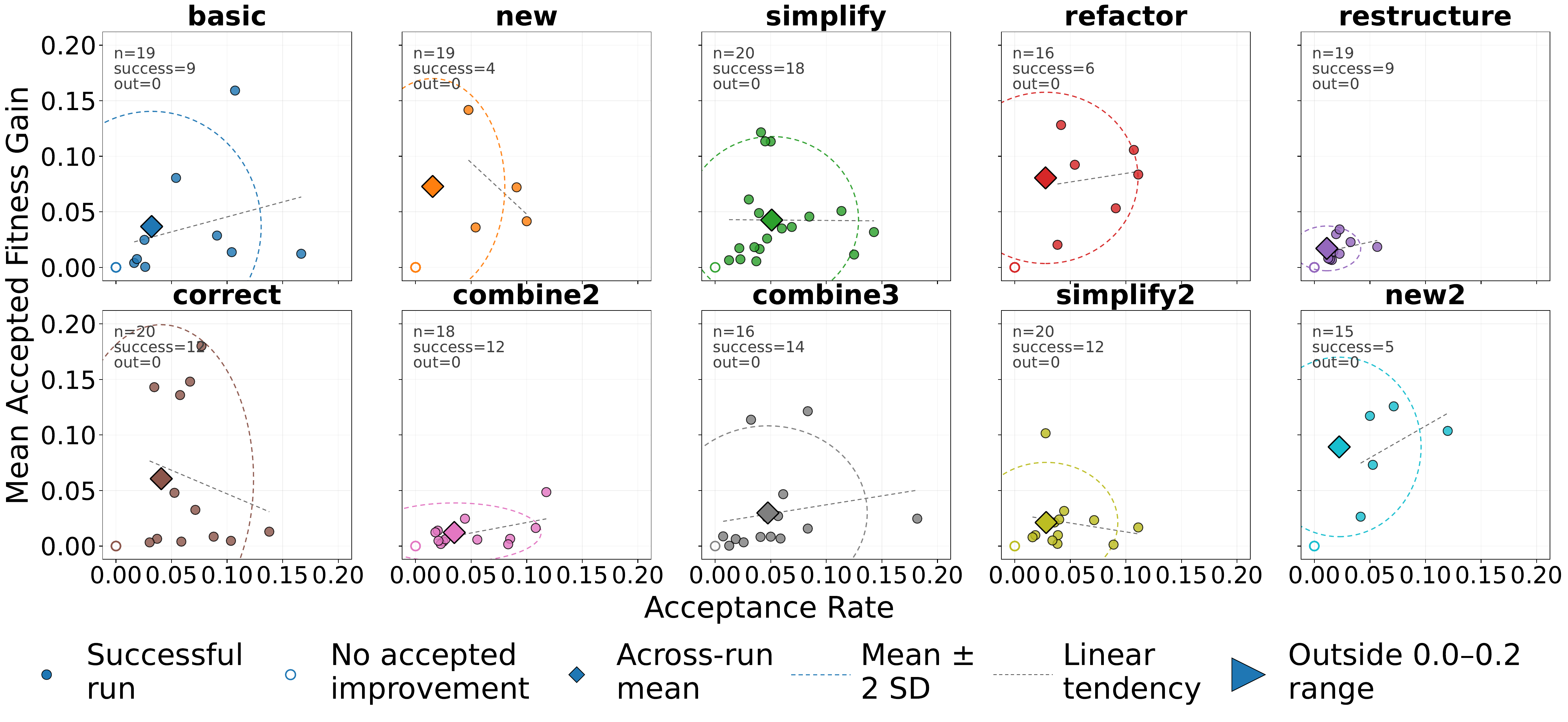}
\caption{Mean accepted fitness gain per operator, for all runs on \textit{Qwen3}. Each plot represents an operator (see Table \ref{tab:colored_blocked_operators} for color code). Ellipse radii are $2$ STDs.}
\label{plot_explr_explt_all_points_qwen}
\end{figure}

The exploration and exploitation plot in Fig.\ref{plot_explr_explt_all_points_gemini} compares how the different operators behave in terms of how often they succeed and how large their successful improvements are. See Figs.\ref{plot_explr_explt_all_points_gemini} and \ref{plot_explr_explt_all_points_qwen} for the two backend LLMs considered.

In this kind of figure, a run is shown as a point whenever that operator was used. Points shown more to the right mean that an operator more frequently produces solutions that become a new best-so-far solution during a run. Points shown higher up mean that successful applications tend to produce larger jumps in fitness. 
So it shows the run-to-run spread in both metrics. A small ellipse means relatively consistent behavior between runs, while a large ellipse means that the operator's behavior is strongly dependent on the run's context.
Since most operators performed in the bottom-left area of the plot, this reflects low acceptance and small gains.
However, \textit{basic} and \textit{correct} for both LLMs show different patterns, with still low acceptance but higher gains. These operators have exploration-like behavior: infrequent success but potentially large jumps. 
The large ellipse of \textit{basic}, \textit{refactor}, \textit{correct}, and \textit{combine3} for Gemini3, as well as \textit{basic}, \textit{new}, \textit{simplify}, \textit{refactor}, \textit{correct}, \textit{combine3}, and \textit{new2}, suggests they are context-sensitive. Those operators may be highly effective for some parent configurations or stages of the search and ineffective in others.
In the Gemini3 subfigure, the \textit{basic} operator is marked with $X$, indicating unusually frequent and large improvements, while \textit{refactor} and \textit{correct} are marked with $\wedge$, indicating large improvements when successful. These markers represent results beyond the figure boundaries in Fig.\ref{plot_explr_explt_all_points_gemini}.

\begin{figure*}[!t]
\includegraphics[width=\textwidth]{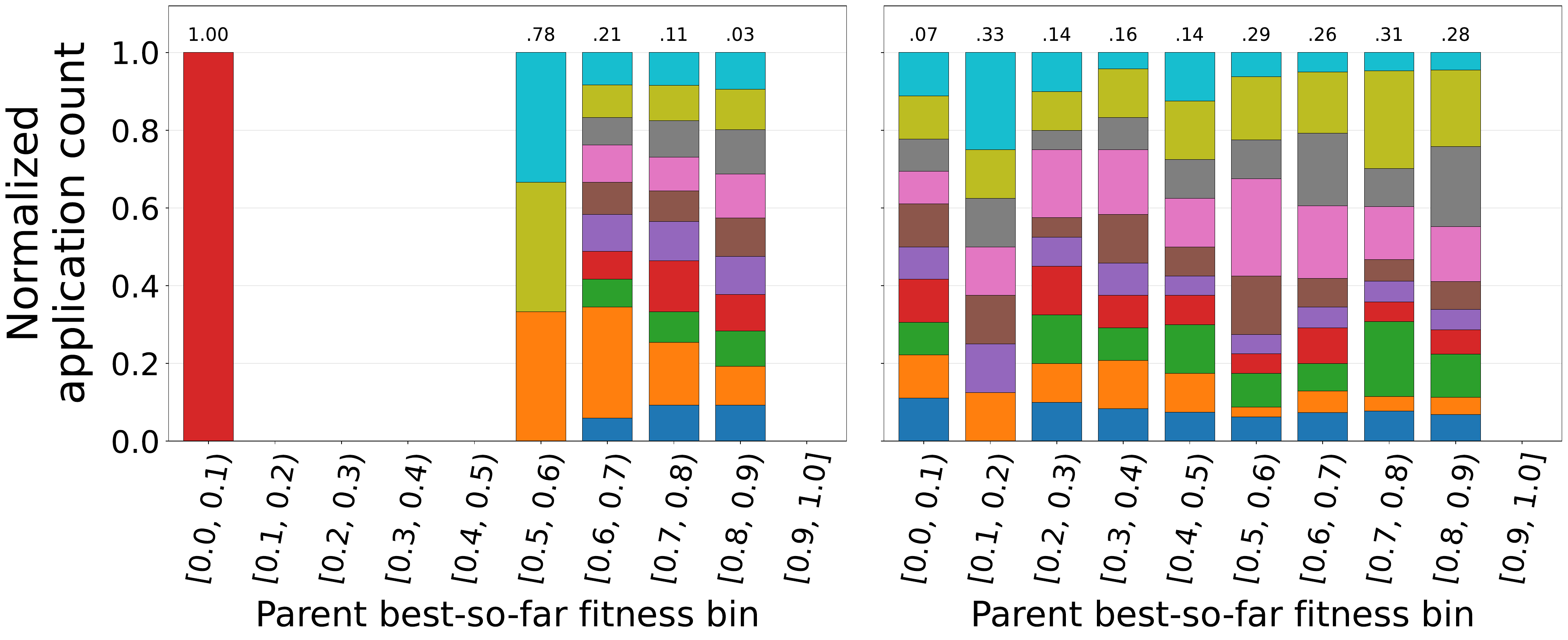}
\caption{Operator selection by parent plot for both LLMs side by side, for the online method. The difference between these two plots is the backend LLM: \textit{Gemini3} on the left and \textit{Qwen3} on the right.}
\label{plot_oper_select_parent}
\end{figure*}

In Fig.\ref {plot_oper_select_parent}, the operator-selection behavior of SW-UCB-L is visible, and changes depending on the parent-fitness region; absence of the bar indicates empty bins with no data for certain regions. Each stacked bar represents the normalized operator-selection frequencies within one of ten equal-width parent-fitness intervals. For both backends, the most frequent selections were: \textit{new2}, \textit{simplify2}, \textit{combine3} and \textit{combine2}. Moreover, \textit{new2} and \textit{combine2} collectively account for a substantial proportion of operator applications across the populated parent-fitness bins, indicating that these operators were frequently selected at different stages of evolution. Each proportion represents their share of all operator applications within the corresponding fitness interval. The \textit{refactor} operator is an outlier in the lowest fitness region for Gemini3.  

\section{Discussion} \label{discussion}
Isolated parent-child comparisons show that prompt operators behave as
distinct search operators rather than interchangeable prompt variants:
They differ in reliability, step size, and structural impact, and no
operator is best across all parent-fitness regions or for both LLM
backbones. This variability is what informed selection can exploit; in Fig.\ref {plot_convergence} from
roughly generation 20 and onward, all informed strategies match or outperform
Random, with SW-UCB-L best (or tied best) for Gemini3 and Geometric-S best
for Qwen3. The differences between informed strategies are small and noisy, though, and should not be over-interpreted.

The complementary characteristics of offline and online methods are
particularly relevant. Offline approaches provide prior knowledge of
operator behavior, whereas online methods can respond to changes
encountered during an individual evolutionary trajectory. Together, these characteristics motivate viewing operator selection as a dynamic component of the search rather than as a fixed sampling rule. In our experiments, all three informed strategies outperformed uniform random selection for both backends, supporting this view. 

\emph{Limitations.} \methodName's isolated design deliberately excludes
historical dependencies and population dynamics. Our experiments are
limited to the MA-BBOB suite, two LLM backbones, and five independent runs
per configuration.

\section{Conclusion} \label{conclusion}
This work investigated mutation and crossover operators and their selection within LLM-driven evolutionary algorithm design. We proposed an isolated parent-child comparison benchmarking methodology, \methodName, to characterize variation operators independently of complete AAD runs, enabling us to examine their effects on optimization performance, reliability, exploration behavior, and structural code modification separately. 
We examine the effectiveness of mutation and crossover operators across different parent fitness levels, and whether informed operator selection can outperform random selection in AAD.

The results show that operator effectiveness varies with parent fitness and evolutionary context, with no single operator consistently dominating across all search stages. Differences between isolated evaluations and full evolutionary runs further highlight the influence of population dynamics. Crossover operators perform competitively with mutation in isolated evaluations and contribute substantially to later-stage improvements. Comparable results for two- and three-parent crossover further demonstrate the potential of LLM-based recombination beyond conventional two-parent settings.

Our observations additionally indicate that knowledge of operator behavior can be exploited during evolutionary search. Both offline strategies and adaptive online approaches achieved higher performance compared to uniform random selection on MA-BBOB. However, the differences between strategies remained relatively small and noisy and require additional research.

Future research should integrate offline operator knowledge with online adaptation, using precomputed selection distributions as initial policies that evolve with new evidence. Improving the explainability of operator selection would clarify decision-making, support task-specific customization of \methodName~for AAD, and enable human-in-the-loop intervention and real-time adjustments.

\bibliographystyle{splncs04}
\bibliography{bibliography}

\newpage

{\appendix
\clearpage\section*{Appendix}

Fig.~\ref{appendix:random_baseline} provides a schematic overview of the \methodName framework used to assess the operator selection strategies introduced in Section~\ref {op_selection_str}, and the underlying evaluation is detailed in Subsection~\ref{evaluation}.

\begin{figure*}[!ht]
    \centering
    \resizebox{\textwidth}{!}{
        \input{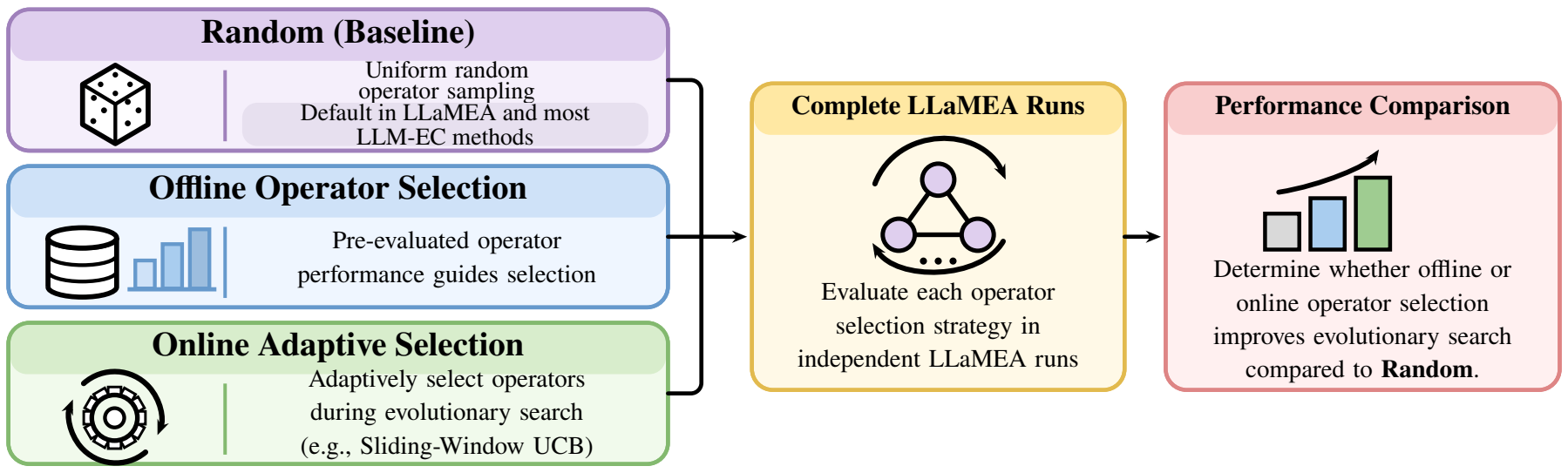}
    }
    \caption{Overview of the \methodName\ for comparing operator selection strategies, where \textit{Random} serves as the uninformed baseline. }
    \label{appendix:random_baseline}
\end{figure*}

To construct a dataset of candidate algorithms at different stages of evolution, we conducted complete LLaMEA runs using the BLADE framework \cite{vanstein2025blade}, as illustrated in Fig.~\ref{appendix:method_setup}. The experimental setup is described in Section \ref{setUp}.

\begin{figure*}[!ht]
    \centering
    \resizebox{\textwidth}{!}{
        \input{figures/method_set_up_diagram}
    }
    \caption{Overview of the \methodName\ set up. }
    \label{appendix:method_setup}
\end{figure*}

\newcommand{\code}[1]{\texttt{#1}}

\begin{table}[!ht]
\centering
\renewcommand{\arraystretch}{1.2}

\caption{Prompt templates for mutation and crossover operators}
\label{tab:templates}

\begin{adjustbox}{width=\linewidth}
\begin{tabular}{>{\centering\arraybackslash}p{0.5\linewidth}>{\centering\arraybackslash}p{0.5\linewidth}}
\toprule
\textbf{Mutation} & \textbf{Crossover} \\
\midrule 

\code{<role>} &
\code{<role>} \\
\midrule 

\code{<problem context>} &
\code{<problem context>} \\
\midrule 

\code{The current population of algorithms already evaluated (name, description, score) is:} &
\code{The current population of algorithms already evaluated (name, description, score) is:} \\
\midrule 

\code{<summaries of solutions in population>} &
\code{<summaries of solutions in population>} \\
\midrule 

\code{The selected solution to update is:} &
\code{The selected algorithms are:} \\
\midrule 

\code{<selected solution with code and feedback>} &
\code{<selected solutions with code and feedback>} \\
\midrule 

\code{<operator message>} &
\code{<operator message>} \\
\midrule 

\code{<output format descriptor>} &
\code{<output format descriptor>} \\
\bottomrule 

\end{tabular}
\end{adjustbox}
\label{tab:mut_cross_table}
\end{table}
Table \ref{tab:mut_cross_table} shows how mutation and crossover operators are incorporated into the full prompts. These templates follow the same layout as in LLaMEA.

\begin{table}[!ht]
\centering
\scriptsize
\caption{Average $\Delta f$ per operator and parent-fitness bin. Values are the mean difference between offspring fitness and the fitness of the best parent.}
\label{tab:operator-bin-performance}
\begin{tabular}{lccccccccc}
\textbf{Operator} & $0.00\!-\!0.12$ & $0.12\!-\!0.25$ & $0.25\!-\!0.38$ & $0.38\!-\!0.50$ & $0.50\!-\!0.62$ & $0.62\!-\!0.75$ & $0.75\!-\!0.88$ & $0.88\!-\!1.00$ & Avg \\
\hline
\multicolumn{10}{c}{\textbf{Gemini 3}} \\
\hline
Basic & \cellcolor[RGB]{37,52,148}\textcolor{white}{0.677} & \cellcolor[RGB]{37,52,148}\textcolor{white}{0.227} & \cellcolor[RGB]{37,52,148}\textcolor{white}{0.300} & \cellcolor[RGB]{37,53,149}\textcolor{white}{0.199} & \cellcolor[RGB]{245,251,210}\textcolor{black}{-0.557} & -- & -- & -- & \cellcolor[RGB]{40,81,162}\textcolor{white}{0.169} \\
New & \cellcolor[RGB]{37,52,148}\textcolor{white}{0.495} & \cellcolor[RGB]{37,52,148}\textcolor{white}{0.423} & \cellcolor[RGB]{37,52,148}\textcolor{white}{0.284} & \cellcolor[RGB]{51,146,188}\textcolor{white}{0.093} & \cellcolor[RGB]{49,141,187}\textcolor{white}{0.100} & -- & -- & -- & \cellcolor[RGB]{37,52,148}\textcolor{white}{0.279} \\
Simplify & \cellcolor[RGB]{37,52,148}\textcolor{white}{0.686} & -- & \cellcolor[RGB]{37,52,148}\textcolor{white}{0.299} & \cellcolor[RGB]{41,94,168}\textcolor{white}{0.155} & \cellcolor[RGB]{147,213,185}\textcolor{black}{-0.186} & -- & -- & -- & \cellcolor[RGB]{37,52,148}\textcolor{white}{0.238} \\
Refactor & \cellcolor[RGB]{37,52,148}\textcolor{white}{0.585} & -- & \cellcolor[RGB]{37,52,148}\textcolor{white}{0.317} & \cellcolor[RGB]{37,52,148}\textcolor{white}{0.215} & \cellcolor[RGB]{56,160,191}\textcolor{white}{0.073} & -- & -- & -- & \cellcolor[RGB]{37,52,148}\textcolor{white}{0.298} \\
Restructure & \cellcolor[RGB]{37,52,148}\textcolor{white}{0.628} & \cellcolor[RGB]{37,52,148}\textcolor{white}{0.339} & \cellcolor[RGB]{37,52,148}\textcolor{white}{0.305} & \cellcolor[RGB]{37,52,148}\textcolor{white}{0.230} & \cellcolor[RGB]{54,154,190}\textcolor{white}{0.081} & -- & -- & -- & \cellcolor[RGB]{37,52,148}\textcolor{white}{0.317} \\
Correct & \cellcolor[RGB]{37,52,148}\textcolor{white}{0.673} & -- & \cellcolor[RGB]{37,52,148}\textcolor{white}{0.312} & \cellcolor[RGB]{39,69,156}\textcolor{white}{0.182} & \cellcolor[RGB]{37,52,148}\textcolor{white}{0.299} & -- & -- & -- & \cellcolor[RGB]{37,52,148}\textcolor{white}{0.367} \\
Combine2 & \cellcolor[RGB]{37,52,148}\textcolor{white}{0.444} & \cellcolor[RGB]{152,215,185}\textcolor{black}{-0.202} & \cellcolor[RGB]{37,52,148}\textcolor{white}{0.345} & \cellcolor[RGB]{40,89,166}\textcolor{white}{0.161} & \cellcolor[RGB]{38,60,152}\textcolor{white}{0.192} & -- & -- & -- & \cellcolor[RGB]{38,63,153}\textcolor{white}{0.188} \\
Combine3 & -- & -- & \cellcolor[RGB]{37,52,148}\textcolor{white}{0.263} & \cellcolor[RGB]{41,97,170}\textcolor{white}{0.152} & \cellcolor[RGB]{83,189,193}\textcolor{black}{0.017} & -- & -- & -- & \cellcolor[RGB]{42,104,173}\textcolor{white}{0.144} \\
Simplify2 & -- & -- & \cellcolor[RGB]{37,52,148}\textcolor{white}{0.341} & \cellcolor[RGB]{37,52,148}\textcolor{white}{0.244} & \cellcolor[RGB]{47,136,186}\textcolor{white}{0.108} & -- & -- & -- & \cellcolor[RGB]{37,52,148}\textcolor{white}{0.231} \\
New2 & -- & -- & \cellcolor[RGB]{37,52,148}\textcolor{white}{0.311} & \cellcolor[RGB]{40,80,162}\textcolor{white}{0.170} & \cellcolor[RGB]{81,188,194}\textcolor{black}{0.020} & -- & -- & -- & \cellcolor[RGB]{40,83,163}\textcolor{white}{0.167} \\
\hline
\multicolumn{10}{c}{\textbf{Qwen 3}} \\
\hline
Basic & \cellcolor[RGB]{62,174,194}\textcolor{black}{0.052} & \cellcolor[RGB]{115,201,189}\textcolor{black}{-0.074} & \cellcolor[RGB]{117,201,189}\textcolor{black}{-0.080} & \cellcolor[RGB]{203,235,183}\textcolor{black}{-0.378} & -- & -- & -- & -- & \cellcolor[RGB]{127,205,187}\textcolor{black}{-0.120} \\
New & \cellcolor[RGB]{55,155,190}\textcolor{white}{0.079} & \cellcolor[RGB]{133,207,186}\textcolor{black}{-0.139} & \cellcolor[RGB]{139,210,186}\textcolor{black}{-0.161} & \cellcolor[RGB]{203,235,183}\textcolor{black}{-0.377} & -- & -- & -- & -- & \cellcolor[RGB]{136,208,186}\textcolor{black}{-0.150} \\
Simplify & \cellcolor[RGB]{47,134,185}\textcolor{white}{0.110} & \cellcolor[RGB]{44,128,184}\textcolor{white}{0.119} & \cellcolor[RGB]{42,106,174}\textcolor{white}{0.142} & \cellcolor[RGB]{203,235,183}\textcolor{black}{-0.377} & -- & -- & -- & -- & \cellcolor[RGB]{96,194,191}\textcolor{black}{-0.001} \\
Refactor & \cellcolor[RGB]{60,169,193}\textcolor{white}{0.059} & \cellcolor[RGB]{82,188,193}\textcolor{black}{0.018} & \cellcolor[RGB]{131,207,187}\textcolor{black}{-0.135} & \cellcolor[RGB]{38,64,154}\textcolor{white}{0.187} & -- & -- & -- & -- & \cellcolor[RGB]{71,184,195}\textcolor{black}{0.032} \\
Restructure & \cellcolor[RGB]{61,172,194}\textcolor{black}{0.055} & \cellcolor[RGB]{98,194,191}\textcolor{black}{-0.009} & \cellcolor[RGB]{109,198,190}\textcolor{black}{-0.050} & -- & -- & -- & -- & -- & \cellcolor[RGB]{96,194,191}\textcolor{black}{-0.001} \\
Correct & \cellcolor[RGB]{50,142,187}\textcolor{white}{0.098} & \cellcolor[RGB]{77,186,194}\textcolor{black}{0.025} & \cellcolor[RGB]{47,134,186}\textcolor{white}{0.110} & -- & -- & -- & -- & -- & \cellcolor[RGB]{55,156,190}\textcolor{white}{0.077} \\
Combine2 & \cellcolor[RGB]{74,185,195}\textcolor{black}{0.028} & \cellcolor[RGB]{114,200,189}\textcolor{black}{-0.069} & \cellcolor[RGB]{117,201,188}\textcolor{black}{-0.081} & \cellcolor[RGB]{84,189,193}\textcolor{black}{0.015} & -- & -- & -- & -- & \cellcolor[RGB]{103,196,190}\textcolor{black}{-0.027} \\
Combine3 & \cellcolor[RGB]{81,188,194}\textcolor{black}{0.020} & \cellcolor[RGB]{122,203,188}\textcolor{black}{-0.099} & \cellcolor[RGB]{124,204,187}\textcolor{black}{-0.108} & \cellcolor[RGB]{160,218,184}\textcolor{black}{-0.229} & -- & -- & -- & -- & \cellcolor[RGB]{123,203,188}\textcolor{black}{-0.104} \\
Simplify2 & \cellcolor[RGB]{43,118,180}\textcolor{white}{0.129} & \cellcolor[RGB]{111,199,189}\textcolor{black}{-0.057} & \cellcolor[RGB]{90,191,192}\textcolor{black}{0.008} & \cellcolor[RGB]{45,128,184}\textcolor{white}{0.118} & -- & -- & -- & -- & \cellcolor[RGB]{62,175,195}\textcolor{black}{0.050} \\
New2 & \cellcolor[RGB]{56,158,191}\textcolor{white}{0.075} & \cellcolor[RGB]{113,200,189}\textcolor{black}{-0.068} & \cellcolor[RGB]{147,213,185}\textcolor{black}{-0.186} & \cellcolor[RGB]{188,229,181}\textcolor{black}{-0.322} & -- & -- & -- & -- & \cellcolor[RGB]{129,206,187}\textcolor{black}{-0.125} \\
\hline
\end{tabular}
\end{table}

In our experiment, we compare the average fitness improvement obtained by each operator as a function of parent fitness. Table \ref{tab:operator-bin-performance} reports the average $\Delta f$ values aggregated into $8$ equally spaced parent-fitness bins.

\begin{table}[!tb]
\centering
\small
\setlength{\tabcolsep}{4pt}
\caption{Operator reliability and structural effects. The recovery rate
measures the proportion of invalid parent programs that are transformed into valid offspring, while
the invalidation rate measures the proportion of valid parent programs that become invalid after
operator application. Reliability is quantified using the recovery and invalidation rates. Code modifications are
quantified using normalized line divergence, relative token-count change, and relative cyclomatic-complexity change.}
\label{tab:operator-meta-effects}
\begin{tabular}{llccccc}
\toprule
\textbf{Model} & \textbf{Operator} & \textbf{Recovery} & \textbf{Invalidation} & \textbf{Divergence} & \textbf{Token} $\Delta$ & \textbf{Complexity} $\Delta$ \\
\midrule
Gemini 3 & \verb|Basic| & 1.000 & 0.110 & 0.863 & 0.095 & 0.083 \\
 & \verb|New| & 0.714 & 0.133 & 0.930 & 0.117 & 0.123 \\
 & \verb|Simplify| & 1.000 & 0.120 & 0.880 & 0.001 & 0.002 \\
 & \verb|Refactor| & 0.857 & 0.090 & 0.825 & 0.109 & 0.110 \\
 & \verb|Restructure| & 0.909 & 0.094 & 0.845 & 0.136 & 0.118 \\
 & \verb|Correct| & 1.000 & 0.095 & 0.894 & 0.123 & 0.117 \\
 & \verb|Combine2| & nan & 0.034 & 1.088 & 0.146 & 0.098 \\
 & \verb|Combine3| & nan & 0.149 & 1.178 & 0.049 & -0.024 \\
 & \verb|Simplify2| & nan & 0.048 & 1.127 & 0.094 & 0.067 \\
 & \verb|New2| & nan & 0.102 & 1.170 & 0.168 & 0.138 \\
\midrule
Qwen 3 & \verb|Basic| & 0.129 & 0.579 & 0.597 & 0.461 & 0.570 \\
 & \verb|New| & 0.202 & 0.725 & 1.298 & 0.299 & 0.360 \\
 & \verb|Simplify| & 0.227 & 0.173 & 0.479 & -0.078 & -0.065 \\
 & \verb|Refactor| & 0.179 & 0.591 & 0.654 & 0.401 & 0.450 \\
 & \verb|Restructure| & 0.120 & 0.478 & 0.651 & 0.471 & 0.561 \\
 & \verb|Correct| & 0.229 & 0.260 & 0.408 & 0.127 & 0.166 \\
 & \verb|Combine2| & 0.090 & 0.400 & 0.893 & 0.570 & 0.577 \\
 & \verb|Combine3| & 0.060 & 0.444 & 1.042 & 0.585 & 0.621 \\
 & \verb|Simplify2| & 0.295 & 0.214 & 0.919 & 0.139 & 0.154 \\
 & \verb|New2| & 0.203 & 0.719 & 1.336 & 0.413 & 0.452 \\
\bottomrule 
\end{tabular}
\end{table}

Reliability measures an operator’s ability to preserve valid programs during evolution. Table \ref{tab:operator-meta-effects} shows operator-dependent differences in reliability. Among the mutation operators, \textit{correct} consistently achieves the highest recovery rate while maintaining one
of the lowest invalidation rates at $1$ and $0.095$ respectively for Gemini3 and \textit{simplify} at $0.227$ and $0.173$ for Qwen3.
Recovery rate measures the proportion of operator applications that produce offspring with positive fitness when all selected parents have zero normalized fitness. Gemini3 achieves high recovery rates for mutation operators, indicating a strong ability to generate functional offspring from zero-fitness parents. The $nan$ values for its crossover operators indicate the absence of qualifying all-invalid-parent cases, rather than unsuccessful recovery. In contrast, Qwen3 exhibits lower recovery rates and higher invalidation rates, suggesting greater difficulty restoring and preserving functional algorithms.

\begin{figure*}[!t]
\includegraphics[width=\columnwidth]{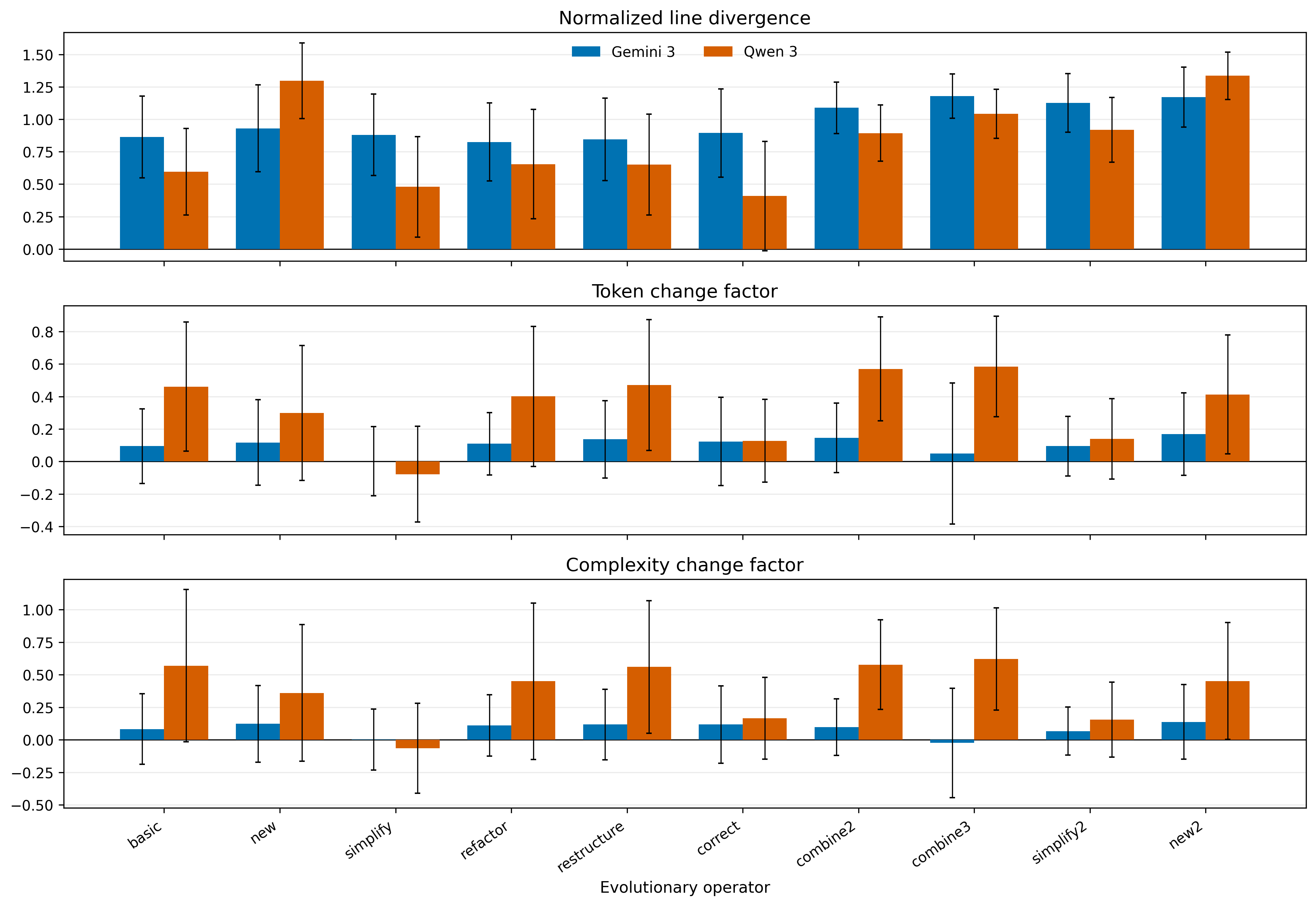}
\caption{Structural effects LLMs comparison. Structural effects of each operator measured by code divergence, relative token-count
change, and relative cyclomatic-complexity change. Values are reported relative to the parent
solution, or the average parent characteristics for multi-parent operators. Error bars indicate one
standard deviation.}
\label{struc_eff}
\end{figure*}

Fig.~\ref{struc_eff} compares the structural effects of evolutionary operators across the Gemini3 and Qwen3 LLM backends. Operators applied with Gemini3 generally produce higher normalized line divergence, indicating more extensive line-level modifications, but smaller average changes in token count and cyclomatic complexity. In contrast, Qwen3 tends to generate larger increases in code size and complexity, with greater variability in these metrics, as reflected by the standard deviations.

Overall, Gemini3 achieves positive average fitness gains across all ten operators, with higher recovery and lower invalidation rates, whereas Qwen3 produces negative average fitness changes for most operators, associated with higher invalidation rates. Despite generating larger programs, Qwen3 does not achieve corresponding fitness improvements, suggesting that increased code size and complexity do not necessarily improve algorithmic performance. Here, token change measures the relative difference in program token count between offspring and parents, rather than LLM API token consumption. The $NaN$ values in Gemini3's crossover recovery rates indicate the absence of parent sets in which all programs were invalid, making recovery rates undefined. These findings highlight the importance of considering both fitness improvement and functional reliability when selecting operators, while accounting for differences in parent-fitness distributions between LLMs.
}
\end{document}